\documentclass[10pt,twocolumn,letterpaper]{article}
\usepackage[review]{cvpr}
\usepackage[T1]{fontenc}
\usepackage{multirow}
\usepackage{array}
\usepackage{siunitx}
\newcommand{\micron}{\ensuremath{\,\mu\mathrm{m}}\xspace}

\definecolor{cvprblue}{rgb}{0.21,0.49,0.74}
\usepackage[pagebackref,breaklinks,colorlinks,allcolors=cvprblue]{hyperref}
\hypersetup{
  pdftitle={A Self-Supervised Foundation Model for Cellular Morphology in Computational Pathology},
  pdfkeywords={Computational Pathology; Foundation Model; Self-Supervised Learning; Cell Representation Learning.}
}

\title{A Self-Supervised Foundation Model for\\Cellular Morphology in Computational Pathology}
\hypersetup{pdfauthor={Kaiwen Sun, Qing Xia, Hui Sun, Wenji Wang, Lixing Tan, Yuting Guo, Jiahao Cui, Shuai Li}}
\author{%
Kaiwen Sun$^{1}$,\quad Qing Xia$^{1*}$,\quad Hui Sun$^{1}$,\quad Wenji Wang$^{1}$,\\
Lixing Tan$^{1}$,\quad Yuting Guo$^{2}$,\quad Jiahao Cui$^{1}$,\quad Shuai Li$^{1}$\\
$^{1}$Beihang University, $^{2}$Beijing Information Science and Technology University\\
{\small\ttfamily xiaqing@buaa.edu.cn}%
}
\makeatletter
\g@addto@macro\@thanks{\footnotetext[1]{Corresponding author: Qing Xia}}
\makeatother

\begin{document}
\maketitle
\begin{abstract}
Computational pathology relies on visual representations that transfer across diagnostic and prognostic tasks. Most pathology foundation models learn from tissue patches, combining information from multiple cells and the surrounding stroma in a single regional embedding. Although effective for tissue-level analysis, this aggregation obscures subtle differences in cell morphology and makes it difficult to distinguish intrinsic cellular features from tissue architecture. We introduce \textbf{CFM}, a cell-centered foundation model designed to capture cellular morphology and the immediate tissue environment. A field-of-view (FOV) study identifies $24~\mu\text{m}$ as an effective crop size. Using morphology-based sampling at this scale, we select 92 million representative cell-centered images from 9.3K whole-slide images (WSIs) spanning 11 cancer types. We continue self-supervised pretraining of a DINOv2 Vision Transformer on these images without cell-type labels. We evaluate frozen encoders on four cell-type and mitotic-morphology classification benchmarks using a common linear-probing protocol. Among 13 models, CFM achieves the highest mean validation balanced accuracy (74.56\%), exceeding its DINOv2 initialization by 7.58 percentage points (pp) and the strongest external baseline by 4.00 pp. CFM ranks first on three of the four benchmarks. These results show that cell-centered self-supervised pretraining yields morphological representations that transfer across cell-level tasks in computational pathology.
\end{abstract}

\par

\begin{figure}[!t]
\centering\includegraphics[width=\columnwidth]{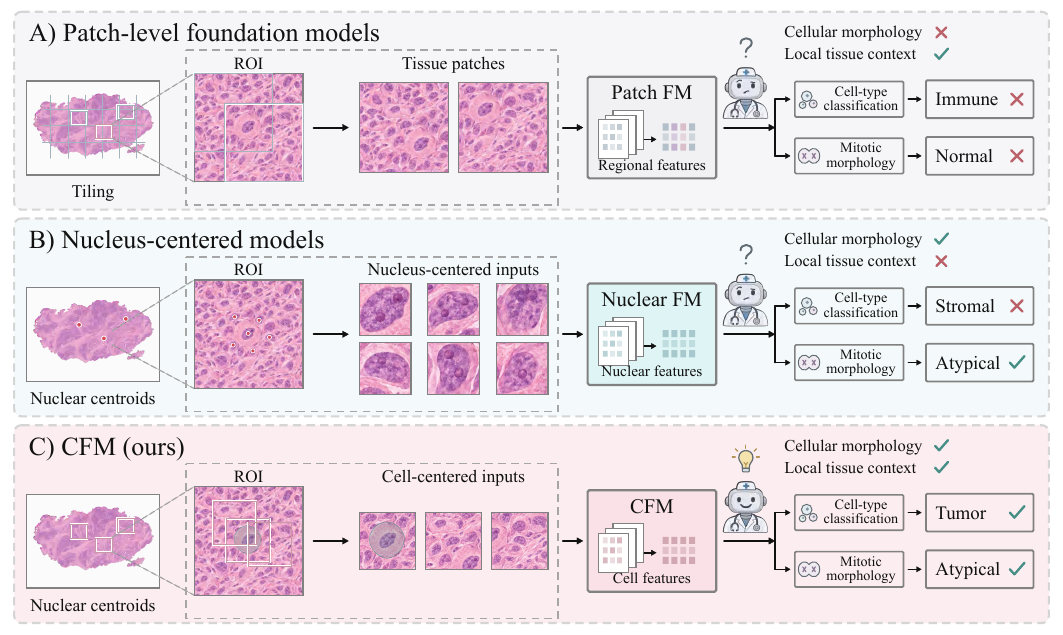}
\caption{\textbf{Representation learning at different spatial scales.} Tissue-patch, nucleus-centered, and cell-centered inputs emphasize different combinations of cellular morphology and local context. CFM uses a 24\micron cell-centered view. Check marks, crosses, and class labels are illustrative, not measured predictions; the diagram does not imply that patch or nuclear encoders cannot support cell-level tasks.}
\label{fig:teaser}
\end{figure}

\section{Introduction}
\label{sec:intro}
Cellular morphology and tissue architecture are fundamental to histopathological diagnosis, tumor grading, and prognostic assessment. Established histological grading systems rely heavily on nuclear atypia and mitotic activity \cite{elston1991}, while the density and spatial organization of tumor-infiltrating immune cells provide important prognostic information \cite{immunoscore2018}. Quantitatively characterizing individual cells in their tissue context is therefore a central objective in computational pathology.

Hematoxylin and eosin (H\&E) staining remains the clinical standard for evaluating tissue and cellular morphology, revealing nuclear chromatin patterns, cytoplasmic features, and the organization of the surrounding stroma in a single section. Its ubiquity and low cost have generated vast archives of digitized whole-slide images (WSIs), enabling large-scale investigations of morphological heterogeneity across diverse patient cohorts \cite{uni,volta}.

Despite the abundance of H\&E WSIs, annotating every cell places prohibitive demands on pathologists' time. Self-supervised learning (SSL) mitigates this bottleneck by learning transferable visual representations directly from unlabeled data. Recent pathology foundation models pretrained on large collections of tissue patches have demonstrated strong generalization across downstream tasks \cite{uni,uni2,hoptimus0,virchow2}, and whole-slide models further aggregate these regional embeddings to capture macro-scale tissue organization \cite{titan,gigapath}. However, a tissue patch is an arbitrary spatial crop that typically encompasses heterogeneous cell populations, whereas an individual cell constitutes a biologically grounded unit for assessing cell identity, nuclear atypia, and mitotic state. Aggregating multiple cells into a single regional representation can dilute cell-specific morphological cues and entangle cellular phenotypes with surrounding tissue architecture. This motivates learning explicit cell-centered representations that align visual features directly with cellular phenotypes while preserving informative local tissue context (Fig.~\ref{fig:teaser}).

Recent studies have explored how to represent individual cells. LEMON \cite{lemon} learns transferable nuclear morphology representations from tightly cropped nuclei, while VOLTA \cite{volta} incorporates cell-environment relationships into contrastive pretraining. We study how to represent each cell in its tissue context, capturing nuclear morphology, visible cytoplasm, and the immediate surroundings in a single image. Building such a dataset at scale requires us to choose an appropriate physical field of view (FOV) and to sample morphologically diverse cells across cancer types. An overly tight crop risks discarding informative extranuclear and contextual cues, whereas an excessively wide FOV introduces confounding neighboring cells and background tissue.

\begin{figure*}[t]
\centering\includegraphics[width=\textwidth]{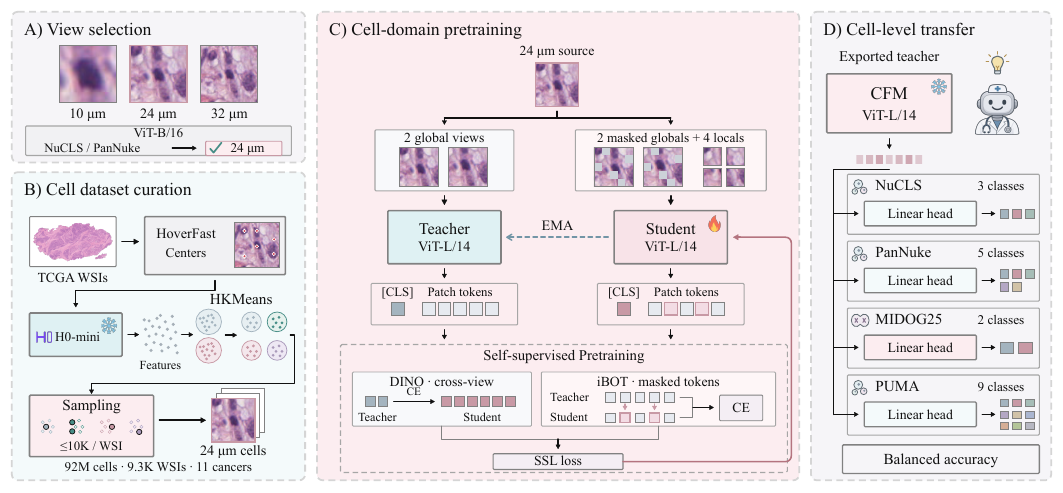}
\caption{\textbf{Overview of CFM.} (A) A supervised field-of-view study guides the choice of a 24\micron cell image. (B) HoverFast localization, frozen H0-mini features, hierarchical clustering, and representative sampling produce a dataset of 92M cell images from 9.3K WSIs across 11 cancer types. (C) Continued DINOv2 pretraining optimizes a student encoder and updates the teacher by exponential moving average. (D) The frozen teacher encoder provides features for task-specific linear classifiers; panel D illustrates three benchmarks, and the full evaluation additionally includes PUMA. Image examples and computational modules illustrate the pipeline.}
\label{fig:overview}
\end{figure*}

We present \textbf{CFM}, a \textbf{C}ell-centered \textbf{F}oundation \textbf{M}odel for morphological representation learning in H\&E histopathology (Fig.~\ref{fig:overview}). We first conduct a supervised FOV pilot study across complementary cell-recognition benchmarks to select a common physical crop size ($24~\mu\text{m}$) for dataset construction. At this scale, we use morphology-based sampling to select approximately 92 million cell images extracted from 9.3K WSIs across 11 cancer types. We then adapt a DINOv2 ViT-L/14 encoder by continuing self-supervised pretraining on these images without cell-type labels. Under a shared frozen-encoder linear-probing protocol across four cell-type and mitotic-morphology benchmarks, CFM achieves the highest mean validation balanced accuracy among 13 evaluated models and ranks first on three of the four tasks. We also examine how transfer performance varies across pretraining checkpoints on NuCLS and PanNuke.

Our main contributions are as follows:
\begin{itemize}
    \item \textbf{Cell-Centered Foundation Model:} We introduce CFM, a self-supervised foundation model pretrained on cell-centered H\&E images to learn transferable representations that jointly preserve cellular morphology and local tissue context.
    \item \textbf{Empirical Field-of-View Analysis:} We measure how physical crop size affects cell recognition across NuCLS and PanNuke, providing an empirical basis for selecting the $24~\mu\text{m}$ extraction scale.
    \item \textbf{Large-Scale Multi-Cancer Cell Corpus:} To our knowledge, CFM is the first cell-centered pathology foundation model pretrained on a dataset curated through hierarchical clustering of individual cells by morphology. Within each slide, we sample representative cells across clusters without using phenotype labels. At the selected FOV, this yields 92 million cell images from 9.3K WSIs across 11 cancer types.
    \item \textbf{Comprehensive Benchmarking:} After continued DINOv2 pretraining, we evaluate the frozen encoder on four benchmarks and compare checkpoints on NuCLS and PanNuke. CFM achieves the highest mean validation balanced accuracy among 13 models, ranking first on NuCLS, MIDOG25, and PUMA.
\end{itemize}

\section{Related Work}
\label{sec:related}

\subsection{Self-Supervised Learning in Histopathology}
\label{sec:related_ssl}
Self-supervised learning is now the predominant approach to learning transferable representations from unlabeled histopathology images. Contrastive frameworks such as SimCLR \cite{simclr} and MoCo v3 \cite{mocov3} maximize agreement between augmented views of the same image while separating representations of different images. In histopathology, CTransPath \cite{ctranspath} extends contrastive learning by mining semantically similar patches as additional positive pairs, whereas REMEDIS \cite{remedis} bridges supervised natural-image pretraining with medical contrastive self-supervision. Masked image modeling (MIM) provides a complementary paradigm, with MAE \cite{mae} reconstructing raw masked pixels and BEiT \cite{beit} predicting discrete visual tokens.

Self-distillation methods such as DINO~\cite{dino} align the output distributions of a student network and a momentum-updated teacher across multi-crop views without explicit negative pairs. iBOT \cite{ibot} integrates self-distillation with masked-token prediction, and DINOv2 \cite{dinov2} further unifies image-level self-distillation, patch-level masked modeling, and feature-distribution regularization. It serves as the backbone for several pathology foundation models \cite{uni,virchow2}. Transfer also depends heavily on how the pretraining data are selected. Chen et al. \cite{curation} demonstrate that hierarchical clustering of patch embeddings for balanced data curation and sampling substantially improves representation quality. CFM extends morphology-driven data curation to the single-cell level and employs DINOv2 for continued self-supervised adaptation.

\subsection{Pathology Foundation Models}
\label{sec:related_fm}
\noindent\textbf{Patch-level foundation models.}
Large-scale self-supervised pretraining on histological tissue patches has yielded powerful general-purpose encoders, including UNI and UNI2-h \cite{uni,uni2}, Virchow2 \cite{virchow2}, and the H-optimus series \cite{hoptimus,hoptimus0}. These models capture rich morphological and architectural features that transfer effectively across diverse diagnostic tasks, while whole-slide models such as GigaPath \cite{gigapath} and TITAN \cite{titan} aggregate patch embeddings to model slide-level context. Although patch-level encoders can be repurposed for cellular tasks, their pretraining operates on multi-cell tissue regions without anchoring on a specific target cell. In contrast, individual cells represent biologically well-defined units whose morphology directly reflects cell identity, nuclear atypia, and mitotic state, motivating dedicated representation learning at cellular resolution.

\noindent\textbf{Cell-level representation learning.}
Methods for extracting cellular features vary in how they define the target cell and its surroundings. CellViT and CellViT++ \cite{cellvit,cellvitpp} derive cell embeddings via nuclear segmentation, while CellDETR \cite{celldetr} uses detection-guided feature extraction. In hematology, DinoBloom \cite{dinobloom} and RedDino \cite{reddino} adapt DINOv2 directly to isolated white and red blood cell images. Within H\&E histopathology, LEMON \cite{lemon} learns nuclear morphology representations from compact, nucleus-centered crops across cancers using MoCo v3 and an adapted DINOv2 objective, evaluating on cell-type classification, mitotic morphology, and spatial gene-expression prediction. VOLTA \cite{volta} pairs cell-level contrastive learning with alignment to separately encoded, cell-masked tissue context. CytoFormer \cite{cytoformer} supervises H\&E cell representations using cell-type labels inferred from paired spatial transcriptomics. PathoCellBench \cite{pathocell} and CellPath-Bench \cite{cellpath} establish systematic benchmarks for cell phenotyping and cross-domain representation transfer.

For CFM, we combine an empirically determined physical field of view ($24~\mu\text{m}$) with morphology-based hierarchical sampling to construct a 92M-cell multi-cancer dataset. We center each unmasked crop on a nuclear centroid to retain nuclear detail, visible cytoplasm, and local tissue context. We then continue pretraining DINOv2 without cell-type or molecular supervision.

\section{Method}
\label{sec:method}
As illustrated in Fig.~\ref{fig:overview}, the CFM pipeline comprises four stages: (1) a supervised field-of-view pilot study, (2) large-scale multi-cancer cell dataset curation, (3) continued self-supervised pretraining, and (4) frozen-encoder downstream evaluation. The pilot study uses annotated cells from NuCLS and PanNuke solely to determine a common physical crop size for extracting cell images from TCGA WSIs. Subsequent TCGA dataset curation and self-supervised pretraining are entirely label-free; we use cell-type annotations only for the pilot study and downstream linear-probing evaluation.

\subsection{Cellular Field of View}
\label{sec:pilot}
\noindent\textbf{Physical crop definition.}
The physical field of view determines how much of each image shows the target cell and how much shows surrounding tissue. Let $W$ denote a WSI, $c = (u, v)$ a detected nucleus centroid, and $r$ the slide resolution in micrometers per pixel ($\mu\text{m}/\text{px}$). A square cell-centered crop of physical side length $s$ is defined as:
\begin{equation}
    x_{c, s} = \mathrm{Crop}\big(W, c, \mathrm{round}(s / r)\big).
    \label{eq:crop}
\end{equation}
Coordinate transformations account for the native WSI pyramid level, and subsequent resizing to the network input resolution preserves the underlying physical FOV. In the pilot study, NuCLS and PanNuke have native resolutions of $0.20$ and $0.25~\mu\text{m}/\text{px}$, respectively; accordingly, a $24~\mu\text{m}$ FOV corresponds to a $120 \times 120$-pixel crop in NuCLS and a $96 \times 96$-pixel crop in PanNuke prior to resizing. We need only the nuclear centroid to extract an unmasked crop that retains nuclear detail, visible cytoplasm, and local tissue context. No whole-cell segmentation is required.

\noindent\textbf{Experimental design.}
To identify an effective extraction scale, we train separate supervised ViT-B/16 classifiers across physical FOVs ranging from $10~\mu\text{m}$ to $32~\mu\text{m}$ on NuCLS and PanNuke, using validation balanced accuracy as the selection criterion. The pilot uses separately trained classifiers to guide crop selection. On PanNuke, both the pilot and the downstream linear probes use fold~1 for validation.

\begin{figure*}[t]
\centering\includegraphics[width=\textwidth]{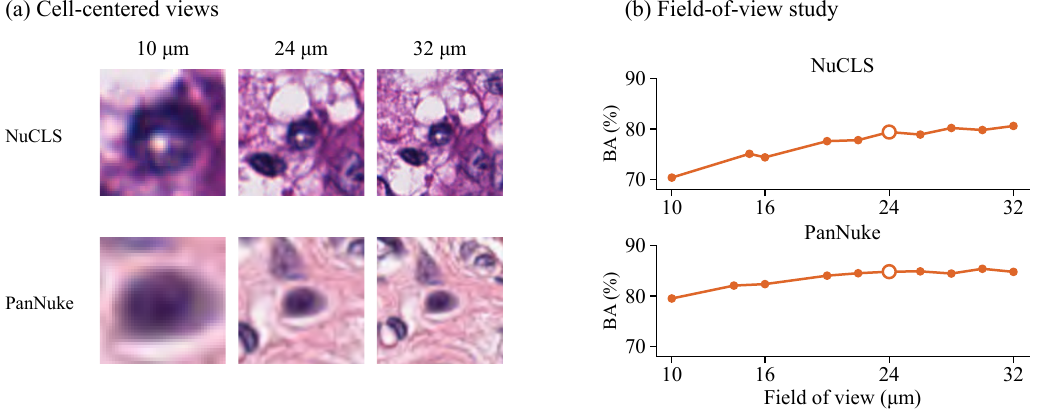}
\caption{\textbf{Choosing the physical extent of a cell image.} (a) The same NuCLS and PanNuke locations at three fields of view, displayed at equal size. (b) Balanced accuracy (BA) of separate supervised ViT-B/16 models at each tested view. Open circles mark the shared 24\micron view, which improves over 10\micron by 9.00 pp and 5.30 pp, respectively. These pilot results guide dataset construction; they are distinct from frozen CFM evaluation.}
\label{fig:pilot}
\end{figure*}

\noindent\textbf{Field-of-view selection.}
As shown in Fig.~\ref{fig:pilot}, expanding the FOV from $10~\mu\text{m}$ to $24~\mu\text{m}$ substantially improves balanced accuracy from 70.40\% to 79.40\% (+9.00 pp) on NuCLS and from 79.52\% to 84.82\% (+5.30 pp) on PanNuke. While task-specific peaks occur at $32~\mu\text{m}$ (80.60\%) on NuCLS and $30~\mu\text{m}$ (85.39\%) on PanNuke, $24~\mu\text{m}$ remains within 1.20 pp and 0.57 pp of these respective maxima while keeping the target cell prominent. We therefore adopt $24~\mu\text{m}$ as the unified extraction scale for large-scale pretraining. Corresponding $10~\mu\text{m}$ and $32~\mu\text{m}$ exports are retained for scale-comparison analyses, though the primary SSL pretraining relies exclusively on $24~\mu\text{m}$ crops. Crop size affects how much cytoplasm is visible, which neighboring cells appear in the image, and how much stromal texture the image captures. The contribution of each remains unclear, as discussed in Sec.~\ref{sec:discussion}.

\begin{table}[t]
\centering\small
\setlength{\tabcolsep}{14pt}
\renewcommand{\arraystretch}{1.08}
\caption{\textbf{The 11-cancer CFM cell dataset.} Cell counts are reported in millions (M), rounded to one decimal place.}
\label{tab:dataset}
\begin{tabular}{lrr}
\toprule
Cancer & WSIs & Cells (M)\\
\midrule
BRCA & 2,674 & 26.7\\
HNSC & 1,062 & 10.0\\
LGG & 1,499 & 15.0\\
KICH & 324 & 3.2\\
KIRP & 653 & 6.5\\
CESC & 575 & 5.7\\
LIHC & 770 & 7.7\\
LUAD & 1,103 & 11.0\\
READ & 349 & 3.5\\
DLBC & 96 & 1.0\\
MESO & 167 & 1.7\\
\midrule
\textbf{Total} & \textbf{9,272} & \textbf{92.0}\\
\bottomrule
\end{tabular}
\end{table}

\subsection{Multi-Cancer Cell Dataset}
\label{sec:dataset}
\noindent\textbf{Dataset composition.}
Our curated pretraining corpus comprises 92,008,648 cell-centered locations extracted from 9,272 TCGA WSIs spanning 11 cancer types (Table~\ref{tab:dataset}), referred to as 92M cells and 9.3K WSIs. Each selected location yields one $24~\mu\text{m}$ training image.

\noindent\textbf{Nuclear localization.}
After segmenting tissue regions, we use HoverFast \cite{hoverfast} to detect nuclei and extract centroids mapped directly to source WSI coordinates. This high-throughput localization defines candidate cell-centered views without tracing whole-cell boundaries.

\noindent\textbf{Morphological feature extraction.}
To capture morphological diversity during data curation, a frozen H0-mini encoder \cite{hoptimus} maps each candidate crop centered at $c$ to a feature embedding $e_c$, stored alongside its WSI coordinates. These embeddings enable morphology-based clustering prior to sampling. We use H0-mini only for offline data curation. It is separate from both the CFM student and teacher networks.

\noindent\textbf{Representative sampling.}
We apply hierarchical $k$-means (HKMeans) clustering to partition candidate embeddings within each slide and sample representative cell locations from the resulting clusters. Given candidate centroids $\mathcal{C}_j$ in WSI $W_j$, the selection process is formulated as:
\begin{equation}
    \mathcal{S}_j = \mathrm{Sample}_B\Big(\mathrm{HKMeans}\big(\{(c, e_c) : c \in \mathcal{C}_j\}\big)\Big),
    \label{eq:selection}
\end{equation}
where $B = 10{,}000$ denotes the nominal per-slide sampling budget and $\mathcal{S}_j$ is the resulting set of selected coordinates. Sampling across clusters aims to retain a range of cell morphologies, including less common ones. The per-slide cap limits the contribution of densely cellular slides. This curation pipeline requires no phenotype labels and imposes no artificial class-balance assumptions.

\noindent\textbf{Coordinate-based cropping.}
Using the selected coordinates $\mathcal{S}_j$, we extract $24~\mu\text{m}$ cell images via Eq.~\eqref{eq:crop}. Auxiliary $10~\mu\text{m}$ and $32~\mu\text{m}$ exports share the exact same underlying coordinates and do not represent additional independent cells.

\subsection{Continued DINOv2 Pretraining}
\label{sec:pretraining}
\noindent\textbf{Encoder initialization.}
We initialize both the student network $f_\theta$ and teacher network $f_\xi$ from the pretrained DINOv2 ViT-L/14 weights \cite{dinov2} and perform continued self-supervised pretraining on our $24~\mu\text{m}$ cell dataset without cell-type labels. Within this architecture, ViT patch tokens encode sub-cellular and local contextual regions, while the entire cell-centered crop serves as the fundamental representation unit.

\noindent\textbf{Multi-crop view generation.}
Data augmentation generates two global views and four local views per cell image. The teacher processes unmasked global views without gradient backpropagation, whereas the student receives masked global views alongside local views. Note that the pixel dimensions of augmented views are distinct from the physical FOV of the source crop, and local crops are not explicitly constrained to center on the target nucleus.

\noindent\textbf{Self-supervised objectives.}
Let $p_\xi$ and $p_\theta$ denote the probability distributions produced by the teacher and student projection heads, respectively. The image-level DINO objective aligns cross-view predictions between the teacher and student:
\begin{equation}
    \mathcal{L}_{\mathrm{DINO}} = \mathbb{E}_{(g, v)} \, \mathrm{CE}\big(\mathrm{sg}[p_\xi(g)],\, p_\theta(v)\big),
\end{equation}
where $g$ is a global teacher view, $v$ is a student view, and $\mathrm{sg}[\cdot]$ denotes the stop-gradient operator. Concurrently, the patch-level iBOT objective reconstructs masked token distributions from the corresponding unmasked teacher view:
\begin{equation}
    \mathcal{L}_{\mathrm{iBOT}} = \mathbb{E}_{g} \frac{1}{|\mathcal{M}_g|} \sum_{k \in \mathcal{M}_g} \mathrm{CE}\big(\mathrm{sg}[p_\xi^k(g)],\, p_\theta^k(\tilde{g})\big),
\end{equation}
where $\tilde{g}$ denotes a masked student view and $\mathcal{M}_g$ is the set of masked token indices. The overall training objective and exponential moving average (EMA) teacher update follow the standard DINOv2 formulation:
\begin{equation}
    \mathcal{L} = \mathcal{L}_{\mathrm{DINO}} + \alpha \mathcal{L}_{\mathrm{iBOT}} + \beta \mathcal{L}_{\mathrm{reg}},
\end{equation}
\begin{equation}
    \xi \leftarrow m\xi + (1 - m)\theta,
\end{equation}
where $\mathcal{L}_{\mathrm{reg}}$ denotes feature-distribution regularization and $m$ is the momentum coefficient. Following pretraining, the teacher encoder $f_\xi$ is exported as the final CFM representation model.

\subsection{Frozen-Encoder Evaluation}
\label{sec:downstream}
We evaluate a single frozen CFM checkpoint across four cell-level benchmarks covering cell-type and mitotic-morphology classification: NuCLS \cite{nucls} (3 superclasses), PanNuke \cite{pannuke} (5 nuclear categories), MIDOG25 \cite{midog25} (normal vs.\ atypical mitosis), and PUMA \cite{puma} (9 cell types, excluding apoptotic cells). All tasks operate on provided cell locations; dataset splits and label mappings are detailed in Sec.~\ref{sec:setup}.

For an input cell image $x_i$ with label $y_i$, the frozen teacher extracts an embedding $z_i$, and a task-specific linear head predicts class probabilities:
\begin{equation}
    z_i = f_\xi\big(T_{\mathrm{eval}}(x_i)\big), \qquad \hat{p}_i = \mathrm{softmax}(A z_i + b).
    \label{eq:linear}
\end{equation}
Only the linear classifier parameters $(A, b)$ are optimized. All compared encoders are evaluated under an identical task-specific linear-probing (LP) protocol, with balanced accuracy as the primary metric and equal weighting across the four benchmarks. For each model, we report the best validation performance achieved within 10 training epochs (Table~\ref{tab:protocol}).

\section{Experiments}
\label{sec:experiments}

\subsection{Experimental Setup}
\label{sec:setup}
\noindent\textbf{Datasets and partitions.}
We evaluate transfer on four public histopathology datasets using the supplied cell coordinates. We exclude detection and segmentation from the evaluation.
\begin{itemize}
    \item \textbf{NuCLS} \cite{nucls}: Evaluated on three superclasses—\texttt{tumor\_any} (combining mitotic and non-mitotic tumor cells), \texttt{nonTIL\_stromal} (stromal cells and macrophages), and \texttt{sTIL} (lymphocytes and plasma cells)—excluding ambiguous and \texttt{other} labels, with a class-stratified 80/20 cell-level split.
    \item \textbf{PanNuke} \cite{pannuke}: Evaluated on five nuclear categories (neoplastic, inflammatory, connective/soft-tissue, dead, and epithelial), using folds 2 and 3 for training and fold 1 for validation (Table~\ref{tab:protocol}).
    \item \textbf{MIDOG25} \cite{midog25}: Binary classification distinguishing normal from atypical mitotic figures at annotated centroids, using a class-stratified 80/20 split.
    \item \textbf{PUMA} \cite{puma}: Nine-class cell-type classification after excluding apoptotic cells, using a custom ROI-grouped partition comprising 44,431 training cells and 14,800 validation cells (with an additional 16,128 cells held out and unused in the reported validation comparison).
\end{itemize}

\begin{table*}[t]
\centering\small
\setlength{\tabcolsep}{5pt}
\caption{\textbf{Cell-level downstream tasks and data partitions.} Counts are processed cell images used in our evaluation, rather than the full original dataset sizes. All four tasks train a linear head for ten epochs and report the epoch with the highest validation balanced accuracy.}
\label{tab:protocol}
\begin{tabular}{llrrr}
\toprule
Dataset & Task & Classes & Training & Validation\\\midrule
NuCLS & Cell-type classification & 3 & 37,938 & 9,485\\
PanNuke & Cell-type classification & 5 & 103,697 & 52,670\\
MIDOG25 & Normal/atypical mitosis & 2 & 9,550 & 2,387\\
PUMA & Cell-type classification & 9 & 44,431 & 14,800\\\bottomrule
\end{tabular}
\end{table*}
We report the best validation score over 10 epochs of linear probing. These scores do not measure performance on an independent test set. We discuss how samples are grouped by source and whether they may overlap with pretraining data in Sec.~\ref{sec:discussion}.

\noindent\textbf{Linear probing and evaluation metrics.}
We freeze each encoder and train a linear classification head for 10 epochs using class-weighted cross-entropy loss, SGD with momentum 0.9, cosine learning-rate decay, and weight decay $5 \times 10^{-5}$. For NuCLS, MIDOG25, and PUMA, we use a batch size of 512, an initial learning rate of 0.001, seed 1, and a minimum learning-rate ratio of 0.005. For PanNuke, we use a batch size of 1,024, an initial learning rate of 0.008, seed 0, and a minimum learning-rate ratio of 0.01. Within each task, we use the same hyperparameters for every encoder.

We adopt balanced accuracy (mean class recall, expressed as a percentage) as our primary metric:
\begin{equation}
    \mathrm{BAcc} = \frac{100}{K} \sum_{k=1}^{K} \frac{\mathrm{TP}_k}{\mathrm{TP}_k + \mathrm{FN}_k}.
\end{equation}
We average the four benchmark scores with equal weights and report differences in percentage points (pp). We run each configuration once.

\noindent\textbf{Baseline encoders.}
We compare 13 pretrained models categorized into three families by pretraining domain and spatial unit: (1) \textit{natural-image encoders}—ResNet-18, ResNet-50 \cite{resnet}, and DINOv2 ViT-B/14 and ViT-L/14 \cite{dinov2}; (2) \textit{patch-level pathology foundation models}—UNI \cite{uni}, UNI2-h \cite{uni2}, CONCH v1.5 \cite{titan}, GigaPath tile encoder \cite{gigapath}, H-optimus-0 \cite{hoptimus0}, H0-mini \cite{hoptimus}, and Virchow2 \cite{virchow2}; and (3) \textit{cell-level foundation models}—LEMON \cite{lemon} and CFM. All external baselines use officially released pretrained weights. ResNets serve as convolutional references, while the original DINOv2 ViT-L/14 provides an architecture-matched baseline to isolate the gains of cell-domain adaptation. We note that encoders differ in native input geometry and preprocessing interfaces (e.g., LEMON natively expects $40 \times 40$-pixel inputs at $0.25~\mu\text{m}/\text{px}$); accordingly, our comparison reflects performance under a standardized downstream LP protocol rather than exact reproductions of each model's native evaluation suite.

\noindent\textbf{Checkpoint evaluation.}
Our main benchmark evaluates a single shared CFM checkpoint (\texttt{5k}) across all four tasks. To assess how transfer changes during pretraining, we also evaluate the \texttt{10k} and \texttt{15k} checkpoints on NuCLS and PanNuke. We retain these original checkpoint identifiers without extrapolating them to effective full-dataset epochs. The supervised FOV pilot (Sec.~\ref{sec:pilot}) employs a different backbone and objective from frozen linear probing and is therefore analyzed separately.

\begin{table*}[t]
\centering\small
\setlength{\tabcolsep}{10pt}
\caption{\textbf{Overall performance on cell-level downstream tasks.} Encoders are grouped into natural-image pretrained encoders, patch-level pathology FMs, and cell-level FMs. We report validation balanced accuracy (\%) using official released baseline weights and shared LP conditions. Each head is selected by its best validation epoch; CFM uses the same 5k encoder checkpoint on all tasks. Mean weights the four tasks equally. Bold and underline mark the highest and second-highest scores in each column, respectively. Model-specific input and readout limitations are described in Sec.~\ref{sec:experiments}.}
\label{tab:main}
\begin{tabular}{lrrrrr}
\toprule
Encoder & NuCLS & PanNuke & MIDOG25 & PUMA & Mean\\\midrule
\multicolumn{6}{l}{\textit{Natural-image pretrained encoders}}\\[2pt]
ResNet-18~\cite{resnet} & 70.21 & 65.24 & 64.17 & 43.42 & 60.76\\
ResNet-50~\cite{resnet} & 71.27 & 66.38 & 62.87 & 46.34 & 61.72\\
DINOv2 ViT-B/14~\cite{dinov2} & 75.61 & 73.01 & 65.66 & 54.94 & 67.31\\
DINOv2 ViT-L/14~\cite{dinov2} & 75.62 & 73.50 & \underline{67.18} & 51.59 & 66.97\\
\midrule
\multicolumn{6}{l}{\textit{Patch-level pathology foundation models}}\\[2pt]
UNI~\cite{uni} & 76.73 & 76.73 & 63.41 & 62.13 & 69.75\\
UNI2-h~\cite{uni2} & 78.03 & \textbf{78.24} & 63.29 & \underline{62.66} & \underline{70.56}\\
CONCH v1.5~\cite{titan} & 72.17 & 67.42 & 60.53 & 43.35 & 60.87\\
GigaPath tile~\cite{gigapath} & 76.83 & 77.51 & 65.61 & 62.17 & 70.53\\
H-optimus-0~\cite{hoptimus0} & \underline{79.87} & 76.93 & 63.18 & 58.91 & 69.72\\
H0-mini~\cite{hoptimus} & 78.70 & 75.68 & 62.79 & 55.82 & 68.25\\
Virchow2~\cite{virchow2} & 78.32 & \underline{77.63} & 65.36 & 59.70 & 70.25\\
\midrule
\multicolumn{6}{l}{\textit{Cell-level foundation models}}\\[2pt]
LEMON~\cite{lemon} & 65.03 & 49.74 & 65.96 & 39.12 & 54.96\\
\textbf{CFM (ours)} & \textbf{80.19} & 76.58 & \textbf{74.35} & \textbf{67.10} & \textbf{74.56}\\
\bottomrule
\end{tabular}
\end{table*}

\subsection{Overall Performance}
\label{sec:results}
As summarized in Table~\ref{tab:main}, CFM achieves 80.19\% balanced accuracy on NuCLS, 76.58\% on PanNuke, 74.35\% on MIDOG25, and 67.10\% on PUMA, yielding a four-task mean of 74.56\%. CFM improves on its DINOv2 ViT-L/14 initialization on all four benchmarks: +4.57 pp on NuCLS, +3.08 pp on PanNuke, +7.17 pp on MIDOG25, and +15.51 pp on PUMA, for a mean gain of 7.58 pp before rounding. Because the architecture and linear-probing hyperparameters are fixed, these gains show the benefit of continued self-supervised pretraining on the curated cell images.

The largest improvement over initialization occurs on the fine-grained nine-class PUMA benchmark (+15.51 pp), while the +7.17 pp gain on MIDOG25 demonstrates strong transferability to subtle mitotic-morphology discrimination. Because physical context, representative sampling, and continued SSL optimization are introduced jointly during adaptation, controlled ablations are needed to isolate their individual contributions.

\subsection{Comparison with Pretrained Encoders}
Across all 13 evaluated encoders, CFM achieves the highest four-task mean balanced accuracy (74.56\%), surpassing the strongest external baseline, UNI2-h (70.56\%), by 4.00 pp (Table~\ref{tab:main}). CFM ranks first on three of the four benchmarks: on NuCLS, it exceeds the score of H-optimus-0 (79.87\%) by 0.32 pp; on MIDOG25, it outperforms the strongest comparator, DINOv2 ViT-L/14 (67.18\%), by 7.17 pp; and on PUMA, it exceeds UNI2-h (62.66\%) by 4.44 pp. On PanNuke, UNI2-h attains the highest score at 78.24\% (+1.66 pp over CFM), followed by Virchow2 at 77.63\%. UNI, ResNet-50, and ResNet-18 record four-task means of 69.75\%, 61.72\%, and 60.76\%, respectively. Overall, while task-specific rankings vary across pretrained encoders, CFM exhibits the most consistent cross-task generalization—particularly on fine-grained cellular phenotyping (PUMA) and mitotic atypia (MIDOG25), where patch-level foundation models tend to underperform.

In our shared LP evaluation, LEMON achieves a four-task mean of 54.96\%. Because LEMON's native physical crop geometry ($10~\mu\text{m}$), preprocessing pipeline, and published evaluation settings differ from our standardized LP configuration, this result should not be interpreted as LEMON's upper-bound performance or as a controlled isolation of FOV effects. Separating the effects of architecture and FOV requires comparisons with matched physical fields of view and model-specific input adapters.

\begin{figure}[t]
\centering\includegraphics[width=\columnwidth]{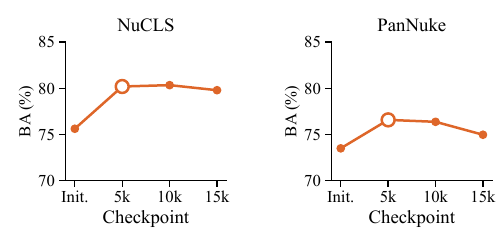}
\caption{\textbf{Frozen transfer across adaptation checkpoints on NuCLS and PanNuke.} Balanced accuracy (BA) is plotted on shared axis scales. Init. denotes the initial DINOv2-L encoder; open circles mark the 5k checkpoint used in the main comparison. NuCLS peaks at 10k and PanNuke at 5k among the recorded checkpoints. Labels identify checkpoints, not audited dataset epochs. Each point is one evaluation.}
\label{fig:checkpoints}
\end{figure}

\subsection{Sensitivity to Pretraining Duration}
We compare transfer performance at three pretraining checkpoints (\texttt{5k}, \texttt{10k}, and \texttt{15k}) on NuCLS and PanNuke (Fig.~\ref{fig:checkpoints}). On NuCLS, balanced accuracy increases slightly from 80.19\% at \texttt{5k} to 80.34\% at \texttt{10k}, before declining to 79.79\% at \texttt{15k}. On PanNuke, performance peaks at \texttt{5k} (76.58\%) and gradually decreases to 76.37\% at \texttt{10k} and 74.97\% at \texttt{15k}. Although every adapted checkpoint outperforms the DINOv2 ViT-L/14 initialization, longer pretraining does not consistently improve linear-probe performance on either benchmark. Studies of specialized hematology foundation models report a similar pattern \cite{dinobloom,reddino}. We retrospectively selected the \texttt{5k} checkpoint for the main evaluation and ran each probe once. Repeating the evaluation with multiple seeds on broader development cohorts would help distinguish training trends from variation between probe runs.

\subsection{Discussion and Limitations}
\label{sec:discussion}
\noindent\textbf{Disentangling local context.}
Our FOV pilot confirms that including information from the immediate surroundings of the nucleus substantially improves cell recognition. However, expanding the physical crop simultaneously introduces cytoplasm, neighboring cells, and stromal texture. Future controlled studies—such as target/context masking, centroid perturbation, and equal-budget pretraining comparing random versus HKMeans sampling across multiple physical scales—are needed to quantify the individual contributions of cellular context and data curation.

\noindent\textbf{Evaluation independence and data splits.}
For each linear probe, we report the best validation score over 10 epochs. Because PanNuke fold~1 also informed the choice of crop size, its score should be interpreted as a validation result, not an independent estimate of test performance. NuCLS and MIDOG25 use cell-level stratified splits, while PUMA uses ROI-disjoint splits without verified patient-level separation. These results therefore do not establish generalization to unseen patients or slides. We have yet to complete a slide-level audit of overlap between the TCGA pretraining data and downstream cohorts. Future evaluations should separate data sources across splits and estimate uncertainty over repeated runs, accounting for correlations among cells from the same slide.

\noindent\textbf{Baseline comparability and broader generalization.}
While official pretrained weights and unified linear-probing hyperparameters standardize downstream training, the encoders differ in model capacity, pretraining corpora, and native input geometries. Verifying native preprocessing adapters—particularly for nucleus-centered baselines such as LEMON—and benchmarking under matched physical FOVs would allow more precise comparisons. Finally, extending evaluation to fine-grained multi-class phenotyping, low-label regimes, and external clinical cohorts will further establish the clinical utility of CFM.

\section{Conclusion}
We introduced \textbf{CFM}, a self-supervised foundation model that learns cellular morphology from cell-centered H\&E images. Our field-of-view study led us to select a $24~\mu\text{m}$ crop size. Using morphology-based hierarchical sampling, we selected 92M cell images from 9.3K TCGA WSIs across multiple cancer types. We continued pretraining DINOv2 on these images without cell-type annotations. With the encoder frozen and the same linear-probing protocol for all models, a single CFM checkpoint outperforms its DINOv2 initialization across all four benchmarks and achieves the highest mean validation balanced accuracy (74.56\%) among 13 evaluated models, ranking first on NuCLS, MIDOG25, and PUMA. The best field of view and pretraining duration both vary by task. These findings support cell-centered pretraining for learning transferable morphological representations. Controlled ablations and evaluations with strictly disjoint data sources will be important in assessing broader diagnostic and prognostic applications.

\clearpage
\section*{LLM Usage Statement}
OpenAI Codex assisted with literature retrieval, English drafting and revision, LaTeX implementation, and code for diagrams and plots. Numerical observations and image assets were supplied in the project materials. The diagrams combine real image examples with schematic computational operations; quantitative plots use the recorded experimental values. No experimental measurements or uncertainty estimates were generated by an LLM. The authors are responsible for checking the scientific content, references, and final submission.
{\small\bibliographystyle{ieeenat_fullname}\bibliography{main}}
\end{document}